\documentclass[11pt]{article}

\usepackage[margin=1in]{geometry}
\usepackage[T1]{fontenc}
\usepackage{lmodern}
\usepackage{microtype}
\usepackage{setspace}

\usepackage{amsmath, amssymb, amsthm, mathtools, bm}
\numberwithin{equation}{section}
\allowdisplaybreaks

\usepackage{graphicx}
\usepackage{booktabs}
\usepackage{enumitem}
\usepackage{algorithm}
\usepackage{algpseudocode}
\usepackage{xcolor}

\usepackage{natbib}
\usepackage[colorlinks, allcolors=blue]{hyperref}
\usepackage[capitalise, noabbrev]{cleveref}

\theoremstyle{plain}
\newtheorem{theorem}{Theorem}[section]
\newtheorem{proposition}[theorem]{Proposition}

\newtheorem{corollary}[theorem]{Corollary}

\theoremstyle{definition}

\theoremstyle{remark}
\newtheorem{remark}[theorem]{Remark}

\crefname{assumption}{Assumption}{Assumptions}

\newcommand{\E}{\mathbb{E}}

\newcommand{\Nodes}{824}
\newcommand{\RtwoDays}{90}
\newcommand{\RtwoExt}{18}
\newcommand{\StatesK}{46}
\newcommand{\DivK}{9}
\newcommand{\RegK}{4}
\newcommand{\DecRtwoSix}{24}
\newcommand{\ExDay}{2026-01-23}

\newcommand{\ARFour}{110}
\newcommand{\GeoFour}{105}
\newcommand{\ARNine}{86}
\newcommand{\GeoNine}{91}
\newcommand{\ARStatesRatio}{8}
\newcommand{\ARDivRatio}{9}
\newcommand{\ARRegRatio}{2}
\newcommand{\ARStatesWins}{16}

\newcommand{\ARRegWins}{7}
\newcommand{\ARStatesAll}{85}
\newcommand{\ARDivAll}{75}

\newcommand{\OutSixMin}{43}
\newcommand{\OutSixMax}{49}
\newcommand{\OutZoneMin}{27}
\newcommand{\OutZoneMax}{73}
\newcommand{\NorthSixMin}{29}
\newcommand{\NorthSixMax}{37}
\newcommand{\TopSalMin}{66}
\newcommand{\TopSalMax}{70}
\newcommand{\TopRollMin}{8}
\newcommand{\TopRollMax}{9}
\newcommand{\BzRollMin}{0.97}
\newcommand{\BzRollMax}{0.98}
\newcommand{\BzSalMin}{0.31}
\newcommand{\BzSalMax}{0.64}
\newcommand{\SFMin}{0.28}
\newcommand{\SFMax}{0.33}

\title{Attention and Saliency in AI Weather Forecasts for Multi-Regional Energy System Modeling}
\author{
  Keunwoo Lim\thanks{Department of Statistics, University of Washington.
    Email: \texttt{kwlim@uw.edu}.}
}
\date{\today}

\begin{document}

\maketitle

\begin{abstract}
Pretrained weather models such as WeatherNext~2 can be understood as generative graph transformers that sample ensembles for thousands of locations. We use these samples in a multi-regional energy system model that sets one operating reserve per region by stochastic optimization. For regionalization, we use attention rollout, a common summary of attention across layers, as a similarity graph between locations and partition it by spectral clustering. We then use decision-focused saliency, a gradient-based attribution, to show which parts of the weather model's internal state drove each region's reserve. We score regions by decision regret, which is approximately the weighted spread of each location's own optimal reserve within its region when costs are smooth. On a U.S.\ winter after the weather model's training period, attention-rollout regions had 8 to 9\% lower regret than states and census divisions of equal number on high-stress days. At the first forecast step, nearly half of the positive saliency was outside the contiguous United States on average, while rollout fields were very similar across regions.
\end{abstract}

\section{Introduction}
Data-driven weather models are beginning to be used as components of decision pipelines. Models such as GraphCast of \citet{lam2023learning}, GenCast of \citet{price2025probabilistic}, and WeatherNext~2 of \citet{alet2025skillful} are based on graph neural networks trained on decades of past weather, and the generative models produce ensembles of forecasts at a lower computational cost than physics-based simulation. One application is energy system modeling, for instance when operating reserves are sized from probabilistic forecasts, as in \citet{de2019dynamic}. Such models are often multi-regional, with locations aggregated into a few regions that are fixed in advance, such as states, as reviewed by \citet{kotzur2021modeler}. These applications usually work with the forecast samples, and the internal quantities of the model, such as the attention between locations and the latent states, have not yet been addressed in this use.

The objective of this paper is to examine whether the internals of the weather model can serve two steps of this pipeline. The first step is the choice of regions, which we call zones in the energy model. In a transformer, attention describes how much each token draws on the others, and attention rollout, a summary of attention across layers proposed by \citet{abnar2020quantifying}, gives each location a distribution over the places that its forecast draws on, so locations with similar distributions may be candidates for the same zone. Unlike fixed regions, such zones can change with each forecast. The second step is the explanation of decisions. Gradient-based saliency attributes an output to the inputs or internal features of a model, and here the output to be explained is a zone's reserve decision, the solution of an optimization problem over all samples.

The main contributions of this paper are as follows:
\begin{itemize}
\item We read the attention rollout and latent states of WeatherNext~2 while it samples ensembles, and form zones by spectral clustering of a similarity graph from attention rollout.
\item We evaluate a choice of regions, including fixed regions such as states, by its decision regret relative to deciding location by location. We also show that, to second order, the regret is a weighted variance of the optimal reserves of individual locations within each region.
\item We define decision-focused saliency, a gradient-based attribution that shows which parts of the weather model's latent states drove each region's reserve, and we compare it with attention rollout on the same forecasts.
\end{itemize}

The rest of the paper is organized as follows. Section~\ref{sec:lit} reviews related work. Section~\ref{sec:zones} describes the weather model and forms zones from attention rollout, using only the weather model. Section~\ref{sec:energy} describes the multi-regional energy model, which accepts any choice of regions, and the decision regret by which these choices are evaluated. Section~\ref{sec:saliency} defines decision-focused saliency, which connects the two. Section~\ref{sec:results} reports experiments with WeatherNext~2 over one U.S.\ winter, and Section~\ref{sec:conclusion} concludes.

\section{Related Work}\label{sec:lit}
\subsection{Data-Driven Weather Models}
As noted in the WeatherNext~3 report of \citet{rasp2026weathernext}, WeatherNext~2 is based on the Functional Generative Network (FGN) of \citet{alet2025skillful},  and it follows the encoder--processor--decoder design of GraphCast. Interpretation of such models is a recent topic, and with sparse autoencoders \citet{macmillan2025towards} find physically interpretable features inside GraphCast. To the best of our knowledge, the attention or latent states of a weather model have not yet been used to group locations into regions or to examine downstream decisions.

\subsection{Attention and Attention Rollout}
Attention lets a transformer weight the information of other tokens in an input-dependent way, as introduced by \citet{vaswani2017attention}. To be transparent, whether these weights explain predictions is debated. In natural language processing, attention weights were found by \citet{jain2019attention} to be frequently uncorrelated with gradient-based measures of importance, whereas \citet{wiegreffe2019attention} noted that the answer depends on what counts as an explanation. Because information is mixed across layers, raw attention weights can be unreliable probes, as \citet{abnar2020quantifying} note, and they proposed attention rollout, which multiplies the attention matrices of successive layers with an identity term for the residual connection. Gradients and attention are combined in the relevance propagation of \citet{chefer2021transformer}, and the question is continues to be discussed. In this paper, we use attention rollout to group locations and gradients to examine decisions.

\subsection{Gradient-Based Saliency}
Saliency maps attribute a model's output to its input or internal features, starting from the input gradients of \citet{simonyan2013deep}. The Grad-CAM method of \citet{selvaraju2017grad} weights the feature maps of a late layer by the gradients of the output, and the saliency in Section~\ref{sec:saliency} applies a similar idea to the latent states of a weather model. In weather prediction, gradients of a forecast with respect to earlier states are known as adjoint sensitivities, and \citet{vonich2024predictability} compute them for GraphCast by backpropagation.

\subsection{Energy System Models and Decision Regret}
Energy system models are often substantial to solve at the resolution of weather data, and the review of complexity reduction by \citet{kotzur2021modeler} describes spatial aggregation of locations into regions as a common step. In a comparison of clustering methods, \citet{frysztacki2022comparison} found political boundaries the least accurate of the aggregation methods they compared. For operating reserves, requirements can be sized from probabilistic forecasts, as in the approach of \citet{de2019dynamic}, and \citet{wang2014dynamic} determine reserve zones daily by statistical clustering. 

\section{Zones from Attention Rollout}\label{sec:zones}

This section describes the weather model and how we read its attention rollout. From the rollout, we compute zones, which are the regions used by the energy model in Section~\ref{sec:energy}.

\subsection{The Weather Model as a Generative Graph Transformer}
WeatherNext~2 maps the state of the atmosphere at two consecutive times, given as temperature, wind, humidity, and other variables on pressure levels and at the surface of a latitude--longitude grid, to the state six hours later, and it is applied repeatedly to forecast further ahead. An encoder maps the grid to latent vectors on the nodes of a spherical mesh, a processor updates these vectors, and a decoder maps them back to the grid. In the 1$^\circ$ variant that we use, the mesh has 10,242 nodes about 240\,km apart, and the processor is a transformer with 16 layers and 4 attention heads in which each mesh node is a token that attends to the nodes within 16 mesh edges. To sample an ensemble, the model draws a 32-dimensional noise vector for each member and feeds it into the normalization layers, so that different noise vectors give different but equally plausible forecasts. The model was trained on ERA5, the public record of past weather described by \citet{hersbach2020era5}, and fine-tuned on operational analyses. We use ERA5 as initial condition and as ground truth. The forecast is used downstream at a set $N$ of $n$ locations, which are the grid points over the area of interest.

\subsection{Reading Attention Rollout}
Let $M$ be the set of mesh nodes of the weather model, and let $L$ and $H$ be the numbers of layers and heads. In layer $l\in\{1,\dots,L\}$ and head $h\in\{1,\dots,H\}$, mesh node $u\in M$ attends to the nodes $v$ in its neighborhood $\mathcal N(u)$, the nodes within 16 mesh edges of $u$, with weights
\[
a^{lh}_{uv}=\frac{\exp\big(q_u^\top k_v/\sqrt{d}\big)}{\sum_{w\in\mathcal N(u)}\exp\big(q_u^\top k_w/\sqrt{d}\big)},\qquad v\in\mathcal N(u),
\]
where $q_u$ is the query vector of node $u$ and $k_v$ the key vector of node $v$ in that layer and head, $d$ is their dimension, and $a^{lh}_{uv}=0$ for $v\notin\mathcal N(u)$. Collecting these weights in the $|M|\times|M|$ matrix $a^{lh}=(a^{lh}_{uv})$, we average over heads, $A_l=H^{-1}\sum_ha^{lh}$, and, following \citet{abnar2020quantifying}, define the attention rollout $R=\tfrac12(A_L+I)\cdots\tfrac12(A_1+I)$, where $I$ is the identity matrix, which accounts for the residual connection. Each row of $R$ is a probability distribution, and row $u$ describes how much the state of mesh node $u$ after the last layer draws on each mesh node before the first. We also record the processor's output $z_u\in\mathbb R^{512}$, the latent state of node $u$ that the decoder maps to the forecast, which Section~\ref{sec:saliency} uses.

We read these quantities while the model samples its ensemble, without changing it. Its attention is computed by a fused kernel that does not return the weights, so we recompute them from each layer's own queries and keys with the model's neighborhoods and scaling. Mesh quantities are mapped to locations by a matrix $B\in\mathbb R^{n\times|M|}$ whose row $B_{i\cdot}$ gives location $i$ inverse-distance weights on its three nearest mesh nodes, a simple proxy for the decoder.

\subsection{Spectral Clustering of the Rollout Graph}
We build a similarity graph on the locations with the $n\times n$ weight matrix $W=BQB^\top$. Each entry $Q_{uv}$ of the $|M|\times|M|$ matrix $Q$ is the average of the cosine similarity of rows $u$ and $v$ of $R$, over the members and over the four forecast steps from 30 to 48 hours ahead. These four steps are the periods of the decision problem in Section~\ref{sec:energy}. Two locations are similar when their states draw on similar parts of the mesh. We partition the graph into $K$ zones with the normalized spectral clustering algorithm of \citet{ng2001spectral}, a popular method for partitioning similarity graphs. Our procedure differs from the standard algorithm in two respects, in that the similarity between locations is measured by the cosine similarity of their rollout rows, and the final $k$-means step weights each location by its demand, consistent with the demand weighting of the regret in Section~\ref{sec:energy}. Let $\Delta$ be the diagonal matrix of row sums of $W$, and let $U$ be the $n\times K$ matrix whose columns are the $K$ eigenvectors of $\Delta^{-1/2}W\Delta^{-1/2}$ with the largest eigenvalues. The rows of $U$, one per location, are scaled to unit length and clustered by $k$-means, with each location $i$ weighted by its demand $D_i$. The zones use only the weather model and are recomputed for every forecast, so they are not fixed.

\section{Energy Model and Decision Regret}\label{sec:energy}
We consider a multi-regional energy model that can be applied to any grouping of the locations into regions, which we call zones. We can therefore compare the rollout zones, fixed regions, and the decision-based reference zones defined below in the same way, by the regret of the reserve decisions that each grouping leads to.

\subsection{The Reserve Problem}
We use a simple two-stage model of operating reserves, in which a reserve is chosen before the weather is known and any shortfall beyond it is penalized afterwards.

\textit{Inputs.} Let $T$ be the set of periods and $s=1,\dots,S$ the members of the forecast ensemble, each a separate sample of the future weather drawn from the weather model, and let $\E$ denote expectation with respect to the uniform empirical distribution of the members. Location $i\in N$ has demand $D_i>0$, firm generation capacity $G_i$, and wind capacity $C_i$. For each member $s$ and period $t$, the forecast temperature $\tau_{its}$ and wind speed $v_{its}$ give the shortfall
\[
\sigma_{its}=\frac{D_i\,m_{its}-C_i\,\mathrm{CF}(v_{its})-G_i}{D_i},
\]
the share of demand that local generation cannot cover. The demand multiplier $m_{its}=1+\alpha_h(\theta_h-\tau_{its})^+ + \alpha_c(\tau_{its}-\theta_c)^+$, with $(x)^+=\max\{x,0\}$, follows the degree-day model of \citet{valor2001daily}, in which demand rises linearly as temperature falls below a heating threshold $\theta_h$ or rises above a cooling threshold $\theta_c$. The capacity factor $\mathrm{CF}(v)\in[0,1]$ is the share of wind capacity that produces power at wind speed $v$, given by a power curve, as in the wind simulations of \citet{staffell2016using}. For the optimization below, the shortfalls $\sigma_{its}$ are the only weather input.

\textit{Problem.} The locations are partitioned into zones $\Pi=\{N_1,\dots,N_K\}$, with $k(i)$ the zone of location $i$ and $D_k=\sum_{i\in N_k}D_i$. Before the weather is known, each zone $k$ chooses a reserve $\eta_{kt}$ per unit of demand for each period $t$, at price $p>0$ per unit, up to a limit $\eta_{\max}>0$. Afterwards, the uncovered shortfall $e_{its}$ of each location is penalized by $\varphi$, a known convex, piecewise linear function with $\varphi(x)=0$ for $x\le0$ that increases for $x>0$. For a fixed partition $\Pi$, the reserves solve
\begin{align*}
V(\Pi)=\min_{\eta,\,e}\quad & \sum_{t\in T}\sum_{k=1}^{K}p\,D_k\,\eta_{kt}+\E\Big[\sum_{t\in T}\sum_{i\in N}D_i\,\varphi(e_{its})\Big]\\
\text{s.t.}\quad & e_{its}\ge\sigma_{its}-\eta_{k(i)t}, && i\in N,\ t\in T,\ s=1,\dots,S,\\
& e_{its}\ge0, && i\in N,\ t\in T,\ s=1,\dots,S,\\
& 0\le\eta_{kt}\le\eta_{\max}, && k=1,\dots,K,\ t\in T.
\end{align*}
We write $\eta=(\eta_{kt})_{k,t}$ and $e=(e_{its})_{i,t,s}$ for the vectors of all reserves and uncovered shortfalls. We denote by $V(\Pi)$ the optimal value, the lowest expected cost that can be reached with the partition $\Pi$. The first term is the cost of holding reserves, and the second is the expected penalty for shortfall that the reserve does not cover. At the optimum, $e_{its}=(\sigma_{its}-\eta_{k(i)t})^+$, and because $\varphi$ is convex and piecewise linear, the problem can be written as a linear program. It separates into one-dimensional problems, one for each zone and period.

\textit{Decision regret.} The finest partition puts every location in its own zone, so that each location chooses its own reserve. We denote this partition by $N$, the set of locations itself. Grouping locations into zones forces them to share one reserve, which adds constraints to the problem, so the optimal cost can only increase, and $V(\Pi)\ge V(N)$ for every partition $\Pi$. We call the difference $V(\Pi)-V(N)$ the decision regret of $\Pi$, the extra expected cost caused by sharing reserves within zones. For a single location, we write $f_{it}(\eta)=p\eta+\E\varphi(\sigma_{it}-\eta)$ for its convex cost, where $\sigma_{it}$ denotes the shortfall as a random variable under the empirical distribution of the members, and $\eta^*_{it}$ for its smallest minimizer on $[0,\eta_{\max}]$.

\subsection{Regret as a Clustering Objective}
The regret of a partition has a second-order form, which we use below.

\begin{proposition}\label{prop:decision}
Assume that, for every location $i$ and period $t$, (i) $0<\eta^*_{it}<\eta_{\max}$, (ii) $f_{it}$ is three times continuously differentiable on a neighborhood of $\eta^*_{it}$, and (iii) $\kappa_{it}=f''_{it}(\eta^*_{it})$ satisfies $\kappa_{it}>0$. For a partition $\Pi$, define for each zone $k$ and period $t$ the weighted mean of the optimal reserves
\[
\tilde\eta_{kt}=\frac{\sum_{i\in N_k}D_i\kappa_{it}\eta^*_{it}}{\sum_{i\in N_k}D_i\kappa_{it}},
\]
the largest spread of optimal reserves within a zone $\delta(\Pi)=\max_{k,t}\max_{i,j\in N_k}|\eta^*_{it}-\eta^*_{jt}|$, and the second-order regret
\[
\Lambda(\Pi)=\frac12\sum_{t\in T}\sum_{k=1}^{K}\sum_{i\in N_k}D_i\kappa_{it}\big(\eta^*_{it}-\tilde\eta_{kt}\big)^2.
\]
Then there exist constants $c_0\ge0$ and $\delta_0>0$, independent of $\Pi$, such that every partition $\Pi$ with $\delta(\Pi)\le\delta_0$ satisfies
\[
\big|V(\Pi)-V(N)-\Lambda(\Pi)\big|\le c_0\,\delta(\Pi)^3.
\]
\end{proposition}

\begin{proof}[Proof sketch]
The argument is a standard second-order expansion. Near its optimal reserve, each location's cost is approximately quadratic, so a zone that shares one reserve has approximately the cost $\Lambda_{kt}(\Pi)$ at the weighted mean $\tilde\eta_{kt}$, with an error of order $\delta(\Pi)^3$.

\textit{Step 1.} For any fixed reserves $\eta$, the objective is minimized over $e$ by $e_{its}=(\sigma_{its}-\eta_{k(i)t})^+$, the smallest value allowed by the constraints, and substituting it gives the objective $\sum_{t}\sum_{i}D_if_{it}(\eta_{k(i)t})$, which depends on $\eta$ alone. Since each $\eta_{kt}$ appears in only one zone and period,
\[
V(\Pi)-V(N)=\sum_{t\in T}\sum_{k=1}^{K}\Big(\min_{\eta}\Psi_{kt}(\eta)-\Psi^*_{kt}\Big),
\quad
\Psi_{kt}(\eta)=\sum_{i\in N_k}D_if_{it}(\eta),\quad
\Psi^*_{kt}=\sum_{i\in N_k}D_if_{it}(\eta^*_{it}).
\]

\textit{Step 2.} Expanding each $f_{it}$ around its minimizer $\eta^*_{it}$ to second order and summing over the zone gives
\[
\Psi_{kt}(\eta)-\Psi^*_{kt}=\Lambda_{kt}+\tfrac12W_{kt}(\eta-\tilde\eta_{kt})^2+O\big(D_k(|\eta-\tilde\eta_{kt}|+\delta)^3\big),
\]
where $\Lambda_{kt} = \Lambda_{kt}(\Pi)$ is the zone's term of $\Lambda(\Pi)$ and $W_{kt}=\sum_{i\in N_k}D_i\kappa_{it}>0$.

\textit{Step 3.} Choosing $\eta=\tilde\eta_{kt}$ shows $\min_\eta\Psi_{kt}-\Psi^*_{kt}\le\Lambda_{kt}+O(D_k\delta^3)$. Conversely, for small $\delta$ the quadratic term dominates the cubic remainder away from $\tilde\eta_{kt}$, so the minimizer stays close to $\tilde\eta_{kt}$ and $\min_\eta\Psi_{kt}-\Psi^*_{kt}\ge\Lambda_{kt}-O(D_k\delta^3)$. Summing over zones and periods gives the claim.
\end{proof}

\begin{corollary}\label{cor:levels}
For each location $i$, let $x_i=(\eta^*_{it})_{t\in T}\in\mathbb R^{|T|}$ be its vector of optimal reserves, with weights $w_{it}=D_i\kappa_{it}$. For each zone $k$, let $\mu_k=(\mu_{kt})_{t\in T}\in\mathbb R^{|T|}$ be an arbitrary vector, called the center of the zone, and write $\mu=(\mu_1,\dots,\mu_K)$. Define the weighted $k$-means objective
\[
J(\Pi,\mu)=\sum_{k=1}^{K}\sum_{i\in N_k}\sum_{t\in T}w_{it}\,(\eta^*_{it}-\mu_{kt})^2.
\]
Then $\Lambda(\Pi)=\frac12\min_\mu J(\Pi,\mu)$, and the minimum is attained at $\mu_{kt}=\tilde\eta_{kt}$. Hence minimizing the second-order regret $\Lambda(\Pi)$ over partitions into $K$ zones is equivalent to the weighted $k$-means problem $\min_{\Pi,\mu}J(\Pi,\mu)$. We call a partition that solves this problem decision-based zones.
\end{corollary}

\begin{proof}[Proof sketch]
For a fixed partition $\Pi$, the objective $J$ is a sum of terms $\sum_{i\in N_k}w_{it}(\eta^*_{it}-\mu_{kt})^2$, one for each zone $k$ and period $t$. Each term is a convex quadratic function of $\mu_{kt}$ and is minimized by the weighted mean $\mu_{kt}=\tilde\eta_{kt}$. Inserting these minimizers gives $J=2\Lambda(\Pi)$, which proves the first claim, and minimizing over $\Pi$ as well proves the second. 
\end{proof}

To solve the weighted $k$-means problem, the algorithm of \citet{lloyd1982least} alternates two steps, assigning each location $i$ to the zone $k$ that minimizes $\sum_{t}w_{it}(\eta^*_{it}-\mu_{kt})^2$ and replacing each center by the weighted mean of its zone.

\begin{remark}[Reference zones]
Decision-based zones use the demands and capacities of the power system as well as the forecast, so they are a reference for groupings that use only the weather model. In our experiments, the penalty is piecewise linear and there are finitely many members, so $f_{it}$ is piecewise linear, its second derivative is zero wherever it exists, and Proposition~\ref{prop:decision} does not apply directly. We therefore keep the idea of the proposition, clustering locations by their vectors of optimal reserves $x_i$, but replace the unavailable curvature weights $D_i\kappa_{it}$ by the demands $D_i$, which amounts to assuming the same curvature at every location.
\end{remark}

\section{Decision-Focused Saliency}\label{sec:saliency}
Saliency connects the two parts of the paper. It attributes the reserve decision of a zone in the energy model of Section~\ref{sec:energy} to the latent states of the weather model in Section~\ref{sec:zones}. We explain zone $k$ through its average reserve $y_k=|T|^{-1}\sum_t\eta_{kt}$, which solves an optimization problem over all members and is therefore a function of every member of the forecast. To differentiate it, we replace the steps of the derivative $\varphi'$ by logistic functions of width $\beta=0.01$, which gives a twice differentiable penalty $\varphi_\beta$. For $0<\eta_{kt}<\eta_{\max}$, implicit differentiation of the zone's first-order condition, the technique that OptNet of \citet{amos2017optnet} uses for optimization layers, gives for $i\in N_k$
\[
\frac{\partial\eta_{kt}}{\partial\sigma_{its}}=c_{its}=\frac{D_i\,\varphi''_\beta(\sigma_{its}-\eta_{kt})}{\sum_{j\in N_k}\sum_{s'=1}^{S}D_j\,\varphi''_\beta(\sigma_{jts'}-\eta_{kt})},
\]
and the derivative is zero when $\eta_{kt}$ is at a bound, $0$ or $\eta_{\max}$. The weights $c_{its}$ are nonnegative, sum to one over the locations of the zone and the members, and are largest for samples whose shortfall is close to a breakpoint of $\varphi$, a point where its slope changes. Backpropagation through the forecast steps then gives the gradient of $y_k$ with respect to the latent state $z^{(r)}_{su}\in\mathbb R^{512}$ of mesh node $u$ after forecast step $r=1,2,\dots$ of member $s$, where each step advances the forecast by 6 hours, and $z^{(r)}_{su}$ is the vector $z_u$ of Section~\ref{sec:zones} at that step and member. We define the saliency of mesh node $u$ at step $r$ as gradient times activation, summed over the members,
\[
\rho^{(r)}_k(u)=\sum_{s=1}^{S}\big(z^{(r)}_{su}\big)^{\!\top}\frac{\partial y_k}{\partial z^{(r)}_{su}},
\]
the first-order contribution of the latent state of node $u$ to the decision. It can be seen as an analogue of Grad-CAM, with a decision in place of a class score. Unlike gradients with respect to the initial condition, it attributes the decision to the internal representation of the model at each forecast step. We backpropagate one step at a time, recomputing each forward step to limit memory, and show the positive part of $\rho^{(r)}_k$.

For comparison with the saliency maps, we also compute a rollout field for each zone. Let $\bar R$ be the average of the rollouts $R$ computed for each member at the forecast steps of the periods in $T$, and let $\omega_k=\sum_{i\in N_k}D_iB_{i\cdot}^\top$ weight the mesh nodes near zone $k$ by demand. The rollout field of zone $k$ is the distribution over the mesh nodes $F_k=\omega_k^\top\bar R/\omega_k^\top\mathbf 1$, where $\mathbf 1$ is the vector of ones. Unlike the saliency map, it does not depend on the decision.

\section{Experiments}\label{sec:results}
\subsection{Setup}
We sampled 16-member ensembles from WeatherNextCyclones\_Mini\_$<$2024, the public 1$^\circ$ mini variant of WeatherNext~2, whose weights were trained on data up to 2023. This lightweight variant runs on a single accelerator and is not expected to match the skill of the operational 0.25$^\circ$ model. Forecasts were initialized at 00\,UTC each day from ERA5 and run to 72 hours on one TPU v5e chip in Google Colab. The \Nodes{} locations are the grid points inside the contiguous United States.

The power system is synthetic, in the spirit of the synthetic grids of \citet{birchfield2016grid} but much simpler, without a transmission network. Demands $D_i$ are drawn from a log-normal distribution, firm capacity is $G_i=1.25\,D_i$ times a random factor in $[0.8,1.2]$, and wind capacity $C_i$ is set so that wind supplies 15\% of demand on average. Wind speed at 10\,m is extrapolated to a hub height of 100\,m with a one-seventh power law, and $\mathrm{CF}$ is a generic power curve with cut-in, rated, and cut-out speeds of 3, 12, and 25\,m/s. The demand parameters are $\alpha_h=0.025$, $\theta_h=15^\circ$C, $\alpha_c=0.03$, and $\theta_c=22^\circ$C. Reserves cost $p=40$ with $\eta_{\max}=1.5$, and the penalty $\varphi$ has slopes 150, 400, and 1000 on the shortfall intervals $[0,0.05]$, $(0.05,0.15]$, and above 0.15, a stepwise shortage price analogous to \citet{hogan2013electricity}. The periods $T$ are the four 6-hour steps at lead times of 30 to 48 hours.

We compared the attention-rollout zones with three baselines. Geographic zones are $k$-means clusters of the coordinates. Administrative zones are fixed regions, the \StatesK{} states, \DivK{} census divisions, and \RegK{} census regions. Decision-based zones (Corollary~\ref{cor:levels}) serve as a reference. The test period covered the \RtwoDays{} days from 1 December 2025 to 28 February 2026. For each day and partition, the reserves are chosen by solving the problem of Section~\ref{sec:energy} with the 16 members. Their cost is then evaluated with $\sigma^{\mathrm{ERA5}}_{it}$, the shortfall of location $i$ in period $t$ computed by the formula of Section~\ref{sec:energy} from the ERA5 temperature and wind speed. We report the realized regret, the difference between this cost for $\Pi$ and for $N$, which can be negative on a single day. High-stress days are the 20\% of days with the largest realized shortfall, \RtwoExt{} days in total. Since the analysis of the model's internals was added after the forecasts were generated, these comparisons are exploratory.

\subsection{Zones from Attention Rollout}
\begin{figure}[htb]
\centering
\includegraphics[width=\textwidth]{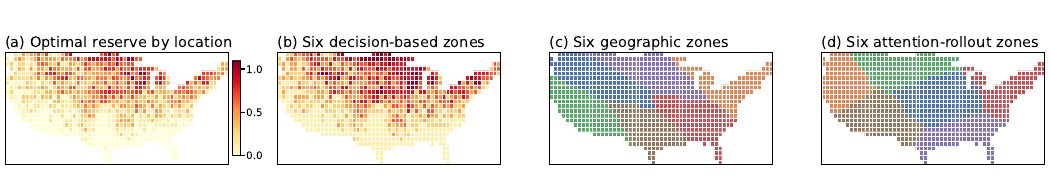}
\caption{The most stressed day of the test period, \ExDay. (a) Optimal reserve by location, averaged over the four periods. (b) Six decision-based zones, ordered by reserve. (c) Six geographic zones. (d) Six attention-rollout zones.\label{fig:zones}}
\end{figure}

Figure~\ref{fig:zones} shows the zones on the most stressed day, \ExDay. The decision-based zones in panel (b) are not contiguous. The attention-rollout zones in panel (d) are contiguous, and their boundaries differ from those of the geographic zones in panel (c).

Table~\ref{tab:regret} reports the regret on high-stress days. With 6 to 46 zones, the attention-rollout zones had lower regret than geographic zones of the same number, for example \ARNine\% against \GeoNine\% with nine zones. With four zones, their regret was higher, \ARFour\% against \GeoFour\%.

Against administrative zones of the same number, the attention-rollout zones had \ARStatesRatio\% lower regret than states and \ARDivRatio\% lower regret than census divisions. In both comparisons, they had lower regret on \ARStatesWins{} of the \RtwoExt{} high-stress days, and on \ARStatesAll{} and \ARDivAll{} of all \RtwoDays{} days, respectively. With four zones, they had \ARRegRatio\% higher regret than census regions and lower regret on \ARRegWins{} of the \RtwoExt{} high-stress days.

\begin{table}[htb]
\centering
\caption{Regret on the \RtwoExt{} high-stress days, as a percentage of the regret of six geographic zones, by number of zones $K$. Administrative zones are census regions ($K{=}4$), census divisions ($K{=}9$), and states ($K{=}46$). Decision-based zones also use the demands and capacities.\label{tab:regret}}
\small
\begin{tabular}{@{}lccccc@{}}
\toprule
Zones & $K{=}4$ & $K{=}6$ & $K{=}9$ & $K{=}12$ & $K{=}46$\\
\midrule
\csname @@input\endcsname table_regret_internal.tex
\bottomrule
\end{tabular}
\end{table}

The decision-based reference zones had \DecRtwoSix\% of the geographic regret with six zones, and lower regret than states, census divisions, and census regions on every high-stress day.

\subsection{Decision-Focused Saliency}
\begin{figure}[htb]
\centering
\includegraphics[width=\textwidth]{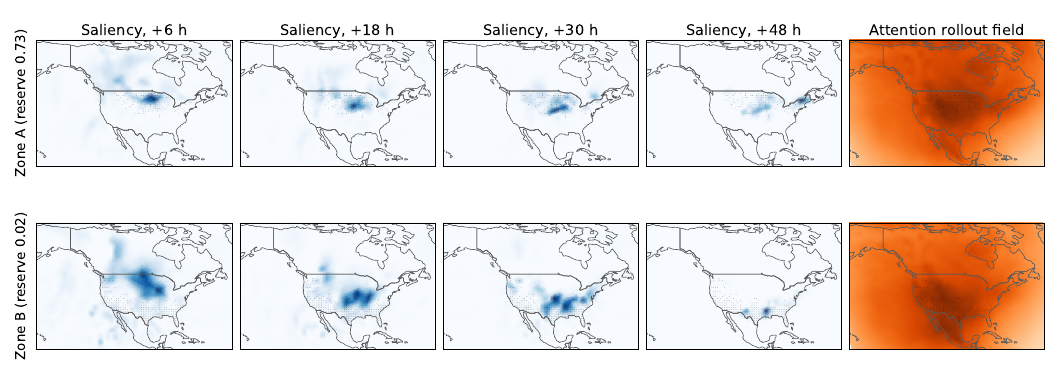}
\caption{Decision-focused saliency of two decision-based zones on \ExDay, with the locations of each zone shown as dots. Columns 1--4 show the positive part of $\rho^{(r)}_k$ at 6, 18, 30, and 48 hours after initialization, each scaled to its maximum. Column 5 shows the rollout field of the zone, averaged over the periods in $T$.\label{fig:saliency}}
\end{figure}

Figure~\ref{fig:saliency} shows the saliency maps of two of the six decision-based zones on the most stressed day, a northern zone with a reserve of 0.73 and a southern zone with a reserve of 0.02. At +6\,h, the largest values were over the northern Great Plains and southern Canada. At later steps, they were closer to each zone, and at +48\,h they were near the zone's own locations. The rollout fields of the two zones, in the last column, are similar.

Table~\ref{tab:saliency} summarizes all six zones on the three most stressed days, which are consecutive. At +6\,h, averaged over zones, the relevance-weighted center of the positive saliency was between 45$^\circ$N and 49$^\circ$N near 105$^\circ$W, \OutSixMin\% to \OutSixMax\% of the positive saliency was outside the contiguous United States, and \NorthSixMin\% to \NorthSixMax\% was north of 49$^\circ$N. For single zones, the share outside ranged from \OutZoneMin\% to \OutZoneMax\%. At +48\,h, almost none of the positive saliency was outside. At +6\,h, the top 5\% of mesh nodes on the map held \TopSalMin\% to \TopSalMax\% of the positive saliency.

\begin{table}[htb]
\centering
\caption{Saliency and attention rollout for the six decision-based zones on the three most stressed days, averaged over zones. ``Center'' is the relevance-weighted center of the positive saliency. ``Outside'' is the share of positive saliency outside the box 24--50$^\circ$N, 66--125$^\circ$W around the contiguous United States. ``Top 5\%'' is the share held by the top 5\% of mesh nodes on the map at +6\,h, for saliency (S) and rollout field (F). ``Between zones'' is the mean correlation between the maps of different zones, with saliency at +6\,h, and ``S--F'' is the correlation between the rollout field of a zone and its saliency at +6\,h.\label{tab:saliency}}
\small
\setlength{\tabcolsep}{3.5pt}
\begin{tabular}{@{}lccccccccccc@{}}
\toprule
& \multicolumn{2}{c}{Center} & \multicolumn{3}{c}{Outside (\%)} & \multicolumn{2}{c}{Top 5\% (\%)} & \multicolumn{2}{c}{Between zones} & \\
\cmidrule(lr){2-3}\cmidrule(lr){4-6}\cmidrule(lr){7-8}\cmidrule(lr){9-10}
Day & +6\,h & +48\,h & +6\,h & +30\,h & +48\,h & S & F & S & F & S--F\\
\midrule
\csname @@input\endcsname table_saliency.tex
\bottomrule
\end{tabular}
\end{table}

For the rollout fields, the top 5\% of mesh nodes held \TopRollMin\% to \TopRollMax\% of the field. The mean correlation between the maps of different zones was \BzRollMin{} to \BzRollMax{} for the rollout fields and \BzSalMin{} to \BzSalMax{} for the saliency maps. The correlation between the rollout field of a zone and its saliency at +6\,h was \SFMin{} to \SFMax{}.

\section{Conclusion}\label{sec:conclusion}
This paper examined two uses of the internals of a pretrained generative weather model in a multi-regional energy system model. Reading the attention rollout and latent states of WeatherNext~2 during sampling, we formed zones from attention rollout and evaluated them by decision regret, which for smooth costs is approximately the weighted spread of each location's own optimal reserve within its zone. On one winter at \Nodes{} U.S.\ locations, the attention-rollout zones had 8 to 9\% lower regret than states and census divisions of equal number on high-stress days, but not lower regret than the four census regions. The decision-based reference zones, which also use the demands and capacities, had \DecRtwoSix\% of the geographic regret with six zones. The decision-focused saliency maps differed between zones, and at the first forecast step nearly half of the positive saliency was outside the contiguous United States on average, while the rollout fields of different zones were very similar. These observations come from one winter and from saliency on three consecutive days, so they should be read with care.

\section*{Acknowledgments}
During the preparation of this work, the author used Claude Opus 5.5 (Anthropic) \cite{anthropic2026claude} for language editing of the manuscript and for assistance in editing and debugging the implementation code. The author reviewed and tested all suggested changes, verified all reported results, and takes full responsibility for the content of this paper.

\bibliographystyle{apalike}
\bibliography{references}

\end{document}